\documentclass{article}

\PassOptionsToPackage{table,HTML}{xcolor}
\usepackage{meituan_style}
\usepackage[utf8]{inputenc}
\usepackage[T1]{fontenc}
\usepackage{amsmath,amssymb}
\usepackage{booktabs}
\usepackage{tabularx}
\usepackage{graphicx}
\usepackage{caption}
\usepackage{enumitem}
\usepackage{microtype}
\usepackage{multirow}
\usepackage{multicol}
\usepackage[numbers,sort&compress]{natbib}
\usepackage{pifont}
\usepackage{siunitx}
\usepackage{url}
\usepackage{hyperref}
\hypersetup{
  colorlinks=true,
  linkcolor=meituanyellow,
  urlcolor=meituanyellow,
  citecolor=meituanyellow
}
\setlist[itemize]{leftmargin=*}
\setlist[enumerate]{leftmargin=*}

\title{MT-HOI: An Egocentric Motion--Tactile Benchmark \\ for Hand--Object Interaction}
\author{Meituan}
\renewcommand{\shorttitle}{MT-HOI}

\fancypagestyle{reportfirstpage}{%
  \fancyhf{}
  \fancyhead[C]{\small\textsc{Technical Report}}
  \fancyfoot[C]{\thepage}

}

\begin{document}
\maketitle
\thispagestyle{reportfirstpage}

\begin{abstract}
\large
Reliable hand–object contact labels are essential for understanding contact-rich interactions, yet individual modalities are limited by visibility, sensor coverage, and geometric errors. We introduce \textbf{MT-HOI}, a benchmark jointly collecting time-aligned egocentric visual, bimanual tactile, and optical motion capture (mocap) data. MT-HOI comprises approximately 100 hours and 43 million frames across 1,800 episodes, 454 tasks, and 219 objects. Human annotators integrate multimodal evidence to provide frame-level contact ground truth per hand–object pair. The dataset associates annotations with object names and interaction types, covers successful manipulation and simulated failures, and provides event-level semantic annotations. The synchronized observations and annotations support applications including hand-pose estimation and evaluation against mocap-based references, hand--object contact detection, visual--tactile learning and pressure prediction, and manipulation-failure analysis. \textbf{Data collection is ongoing, and the dataset continues to expand.}

\vspace{\baselineskip}
\noindent Project page: \url{https://gdwang08.github.io/mt-hoi/}.

\end{abstract}

\section{Introduction}
\label{sec:intro}

Hand--object interaction (HOI) is fundamental to embodied intelligence, underpinning the
understanding of physical contact and the learning of manipulation skills. In contact-rich tasks
such as grasping, manipulation, and tool use, accurate hand--object contact determination is
essential for analyzing interactions, training embodied models, and retargeting human motion to
robots. Vision typically infers contact indirectly from appearance and geometry and is susceptible
to occlusion, viewpoint changes, and depth ambiguity. Tactile sensing directly records pressure
changes within sensor-covered areas, providing complementary physical evidence for contact
determination.

Existing HOI datasets have evolved from purely visual and geometric observations to incorporate
tactile sensing. HOI4D~\cite{liu2022hoi4d} and HOT3D~\cite{banerjee2025hot3d} provide an important foundation for hand tracking
and object pose estimation, while TouchAnything~\cite{zhou2026touchanything},
EgoTactile~\cite{zeng2026egotactile}, TouchScale~\cite{li2026touchscale500hourshuman}, and
ACE-Data-0~\cite{cao2026acedata0humancentricambientcapture} further introduce tactile sensing,
advancing contact-pressure prediction and visuo-tactile learning. However, contact labels derived
directly from tactile glove pressure readings inherit the sensors' limitations in coverage,
sensitivity, and noise. Reliable contact annotation therefore requires combining multiple
observations to verify actual hand--object contact.

\begin{figure}[t]
\centering
\includegraphics[width=\textwidth,height=0.58\textheight,keepaspectratio]{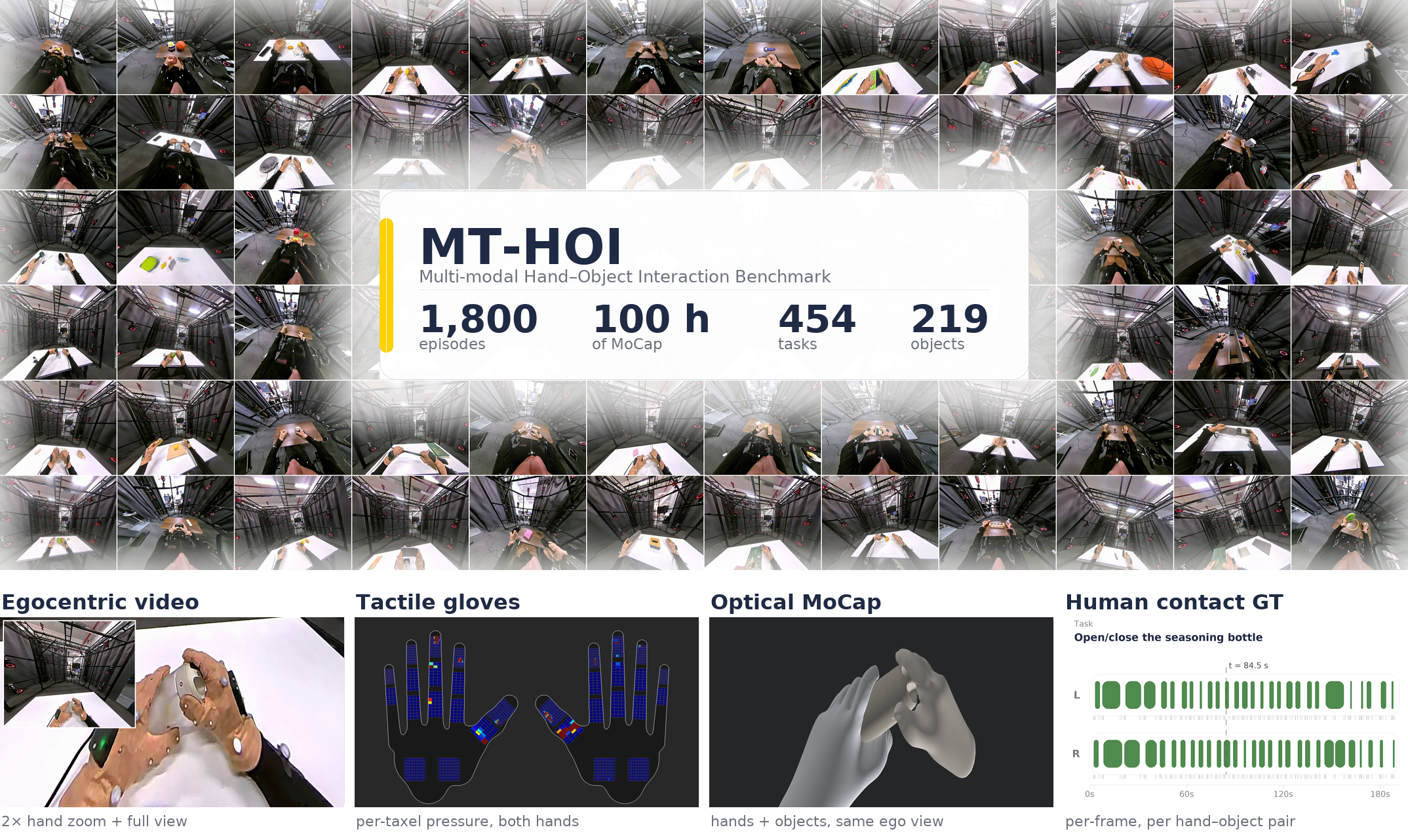}
\caption{\textbf{MT-HOI.} The benchmark comprises approximately 100 hours and
43 million frames across 1,800 episodes, 454 tasks, and 219 objects, with egocentric video,
bimanual tactile and mocap data, and scanned object meshes. Below, a representative episode
is illustrated with a cropped egocentric view and
full-view inset, time-aligned bimanual tactile pressure maps, and mocap-based hand meshes
rendered with scanned object meshes from the same viewpoint. The per-hand contact timelines,
derived from human annotations, illustrate differences in contact timing between the left and right
hands within the episode. The dashed line marks the visualized instant.}
\label{fig:teaser}
\end{figure}

Each modality provides contact evidence with different limitations. Tactile sensing may miss
contact outside sensor-covered areas or under light loads and may be affected by noise and
baseline drift. Vision is susceptible to occlusion, while overlapping image projections make
actual contact difficult to distinguish from spatial proximity. Optical mocap
can reconstruct hand--object motion, although tracking and surface-model errors affect geometric
judgments. In particular, markers mounted on a tactile glove are displaced from the underlying hand
surface, complicating articulated hand reconstruction. The failure conditions of these modalities
only partially overlap; combining their complementary evidence on a common timeline helps
annotators determine contact states more reliably than any single modality alone.

We therefore build a visual--tactile--mocap acquisition system and construct the MT-HOI
benchmark (Fig.~\ref{fig:teaser}), comprising approximately 100 hours and 43 million frames across
1,800 episodes, 454 tasks, and 219 objects. Hardware synchronization events and periodic clock-offset
correction align the three observation streams. Annotators integrate multimodal evidence to
provide frame-level binary contact ground truth (GT) for each hand--object pair, associated with
hand side, object name, and interaction type, such as grasping or pressing. These human labels
provide a common reference for contact detection evaluation.

To recover hand motion beneath the tactile gloves, we fit an articulated hand model to mocap
markers while accounting for their offsets from the hand surface. We calibrate the marker attachments
for each session and use the resulting layout to reconstruct motion over time
(Sec.~\ref{sec:setup}; Appendix~\ref{sec:glove_compensation}). The external multi-camera mocap
system can provide complementary 3D hand-pose evidence when the hand is occluded in the egocentric
view, provided that sufficient markers remain visible to the mocap cameras. The resulting poses and
meshes serve as mocap-based references, rather than independently verified anatomical ground truth.

The collected tasks cover both successful manipulation and simulated manipulation
failures, such as an object slipping after being grasped, with corresponding semantic annotations
for manipulation-failure events. Contact state and manipulation failure describe low-level
physical contact and high-level manipulation outcomes, respectively. Joint coverage of successful
and failure cases broadens the range of interactions and supports contact and tactile analyses
during manipulation failures.

The time-aligned observations, reconstructed hand motion, and human contact annotations support
hand-pose estimation and evaluation against mocap-based references, hand--object contact detection,
visuo-tactile learning and pressure prediction, and the analysis of manipulation failures.

Our main contributions are as follows.

\begin{enumerate}
  \item We build a time-aligned visual--tactile--mocap acquisition system and introduce a
        glove-aware hand-motion reconstruction pipeline that accounts for marker offsets. Annotators
        combine evidence from the three modalities to provide frame-level contact ground truth for
        hand--object pairs.
  \item We construct the MT-HOI benchmark to cover successful manipulation and simulated
        manipulation failures, providing semantic annotations for hand side, object name,
        interaction type, and manipulation-failure events. The resulting benchmark supports
        hand-pose evaluation, contact detection, visuo-tactile learning, pressure prediction, and
        failure analysis.
\end{enumerate}

\section{Related Work}
\label{sec:related_work}

\subsection{HOI Datasets and Benchmarks}

2D HOI datasets capture diverse interactions in images and videos. 100DOH~\cite{shan2020understanding}
provides hand locations, contact states, and object bounding boxes, while
HANDS23~\cite{cheng2023towards} offers detailed hand--object annotations.
EgoHOS~\cite{zhang2022fine} provides fine-grained segmentation in egocentric images.
HOIST~\cite{narasimhaswamy2024hoist} annotates hand-held objects for segmentation and tracking,
while EPIC-KITCHENS VISOR~\cite{darkhalil2022epic} provides pixel-level hand and active-object
annotations with temporal trajectories. However, image-space annotations alone do not directly
characterize 3D geometry or tactile signals.

3D datasets such as HOI4D~\cite{liu2022hoi4d}, DexYCB~\cite{chao2021dexycb},
ARCTIC~\cite{fan2023arctic}, HOT3D~\cite{banerjee2025hot3d}, and
SHOW3D~\cite{Rim_2026_CVPR} provide complementary geometric supervision for hand--object
interactions through different capture and reconstruction pipelines. Contact inferred from
surface proximity, as in ARCTIC, depends on tracking accuracy,
surface models, and distance thresholds, and may not indicate physical contact. MT-HOI combines
egocentric vision, mocap, and tactile measurements to support human annotation of
hand--object contact events.

\subsection{Tactile Sensing and Contact Estimation}

Tactile datasets provide direct sensor measurements for contact understanding and visuo-tactile
learning. EgoPressure~\cite{zhao2025egopressure} records interactions on a pressure-sensing
surface, while OpenTouch~\cite{song2025opentouchbringingfullhandtouch} and
EgoTactile~\cite{zeng2026egotactile} use tactile gloves. OpenTouch contains approximately
5.1 hours of raw data across 14 types of everyday environments.
EgoTouch, introduced by TouchAnything~\cite{zhou2026touchanything}, records approximately
20 hours of interaction and provides motion information for 21 hand joints using mocap gloves.
Larger collections include ACE-Data-0~\cite{cao2026acedata0humancentricambientcapture}, with
approximately 150 hours in real homes, and TouchScale~\cite{li2026touchscale500hourshuman}, with
approximately 500 hours and 87,000 manipulation clips.

Beyond data collection, TouchSight~\cite{zhou2026touchsightbarehandedtactileprediction} uses
generative re-rendering to reduce the visual interference of gloves, while TouchScale checks
tactile responses against wrist video to identify suspected sensor failures. OpenTouch
uses visual and tactile information to generate annotations and evaluates their quality through
human verification. These approaches improve data usability, but labels derived from pressure
readings remain sensitive to sensor coverage, sensitivity, and noise. In MT-HOI, annotators
integrate time-aligned visual, tactile, and mocap evidence to mark hand--object contact
events, defined as intervals from contact to separation. Frame-level contact states can then be
derived from these intervals as a reference for evaluating single-modality contact detection.
\section{MT-HOI Dataset}
\label{sec:method}

\subsection{Acquisition and Alignment}
\label{sec:acquisition}

\subsubsection{System Setup}
\label{sec:setup}

\begin{figure}[h]
\centering
\includegraphics[width=\textwidth]{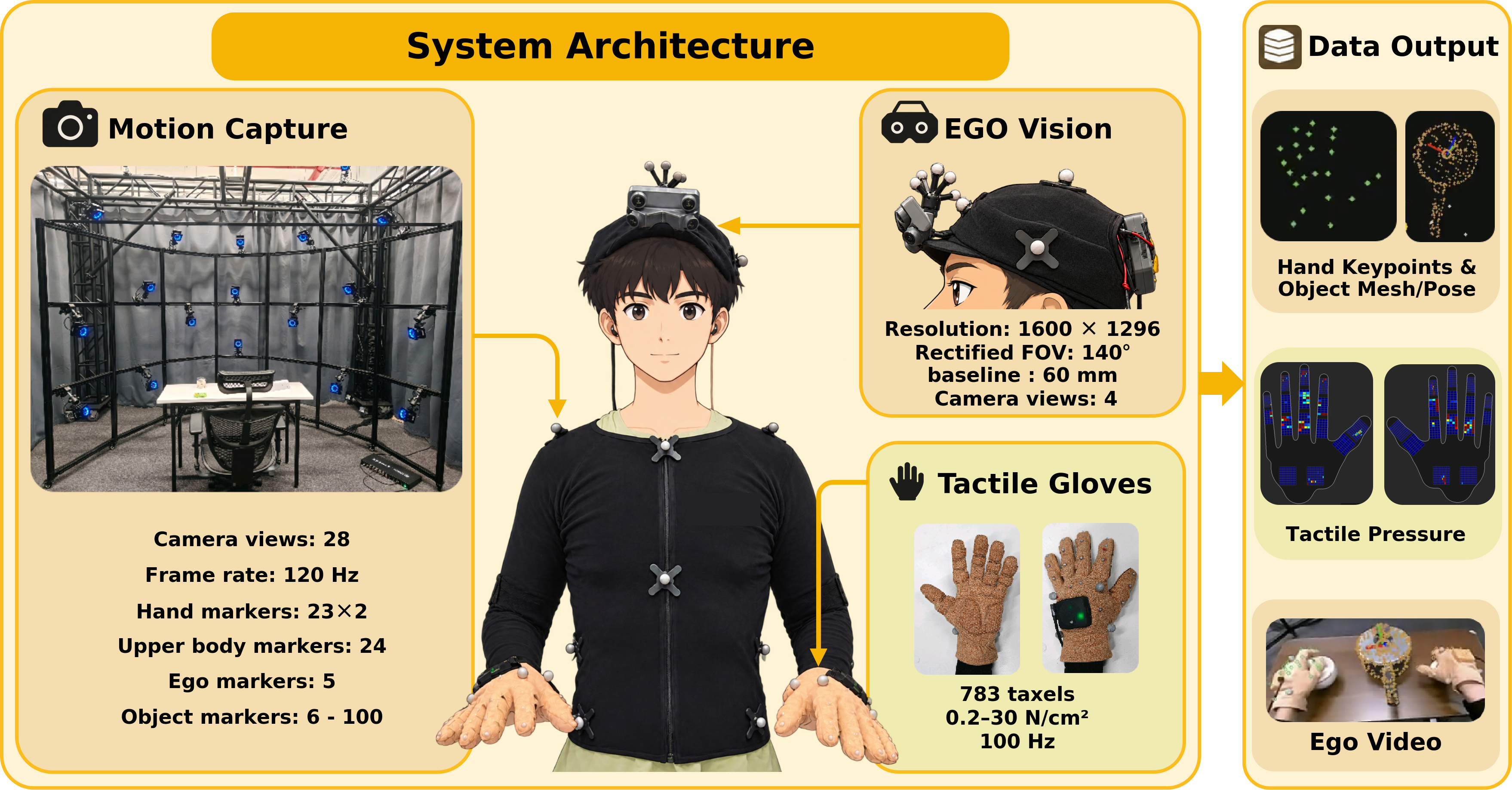}
\caption{\textbf{MT-HOI acquisition system.} The setup combines a head-mounted egocentric camera
rig, bimanual tactile gloves, and optical mocap to record visual, tactile, and motion data.}
\label{fig:system}
\end{figure}

The acquisition system comprises a head-worn cap equipped with four fisheye cameras for
egocentric (ego) video capture, bimanual tactile gloves, and an OptiTrack optical mocap
system. Retroreflective markers are placed on the cap, gloves, mocap suit, and objects selected for
tracking. The cameras record egocentric images, the gloves measure pressure over their sensing
areas, and mocap reconstructs 3D hand, upper-body, and object motion. The independently clocked
streams are aligned on a common timeline through hardware synchronization events and periodic
clock-offset correction (Sec.~\ref{sec:sync}). Calibration relates the camera and mocap coordinate
frames, while tactile measurements are organized by hand side and sensing region.
Table~\ref{tab:sensors} summarizes the sensor configuration, and Fig.~\ref{fig:system} illustrates
the overall setup.

\begin{figure}[t]
\centering
\includegraphics[width=\textwidth]{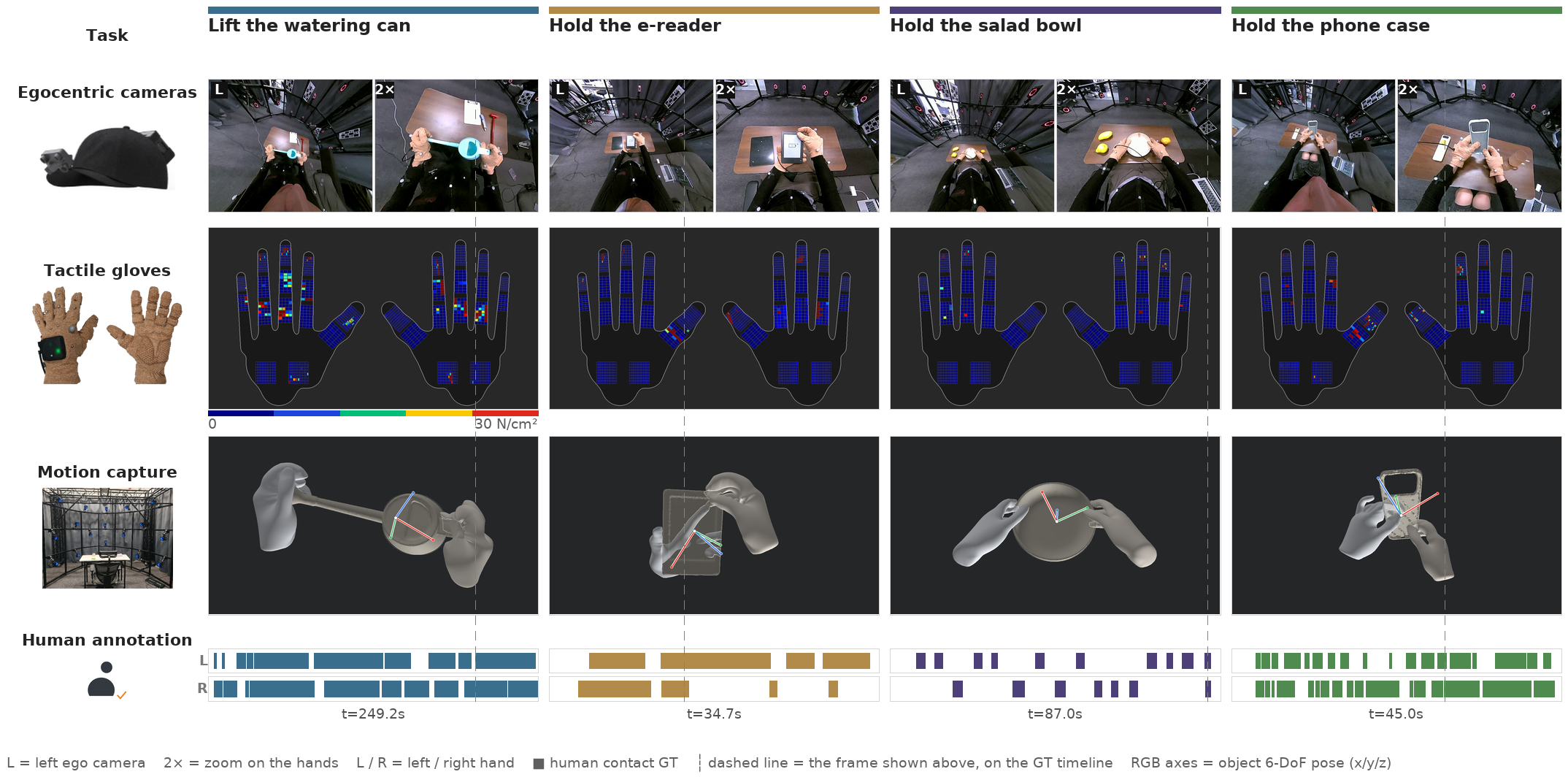}
\caption{\textbf{Multimodal manipulation examples from MT-HOI.} Each column shows a front-left
egocentric frame and magnified crop, bimanual tactile pressure maps, mocap-based hand meshes with a
scanned-object mesh, and per-hand contact-event timelines based on human annotations. Each contact
event spans an interval from hand--object contact to separation. Dashed lines mark the displayed
instants.}
\label{fig:dataset_examples}
\end{figure}

\paragraph{Egocentric vision.}
The cap integrates four fisheye cameras: a front-facing parallel stereo pair and a
side-facing pair. The calibrated front stereo pair captures synchronized images at
$1600\times1296$ and \SI{30}{Hz}. Metric depth can be triangulated from the stereo pair without
an additional depth sensor. Retroreflective markers
on the cap define a rigid body tracked by mocap. When tracking is valid, its pose and the calibrated
camera-to-rigid-body transform yield the camera pose in the mocap world frame. This enables mocap
markers and reconstructed hand and object geometry to be transformed into the calibrated camera
frame and projected onto the corresponding egocentric images.

\paragraph{Tactile gloves.}
The operator wears one tactile glove on each hand. Each glove places 783 tactile units (taxels)
over 15 sensing regions on the five fingers and the palm, with a taxel pitch of \SI{1.5}{mm},
covering the typical grasping surface; the normal pressure range is \SIrange{0.2}{30}{N/cm^2}
with a resolution of \SI{0.05}{N/cm^2}. Data are streamed over wired USB at a nominal rate of
\SI{100}{Hz}. Markers mounted on the glove allow pressure and hand motion to be measured
using the same worn instrument. We organize tactile readings by hand side and sensing region to
represent pressure distributions during manipulation.

\paragraph{Optical mocap.}
The OptiTrack infrared optical mocap system tracks retroreflective markers at
\SI{120}{Hz}; the Motive software reconstructs hand, upper-body, and object motion. The 23 markers
on each glove support hand-motion estimation; 21 markers per hand are used to fit MANO and
recover 21 hand joint locations. The 32 markers on the mocap suit support reconstruction of 13 upper-body joints, including the
shoulders, elbows, wrists, chest, neck, and head. Fixed markers on tracked objects provide their
6-DoF poses in the mocap world frame. Pre-scanned object meshes are registered to these marker
configurations using sparse point correspondences, allowing tracked poses to place the meshes in
the scene, as described below.

\begin{figure}[t]
\centering
\includegraphics[width=\textwidth]{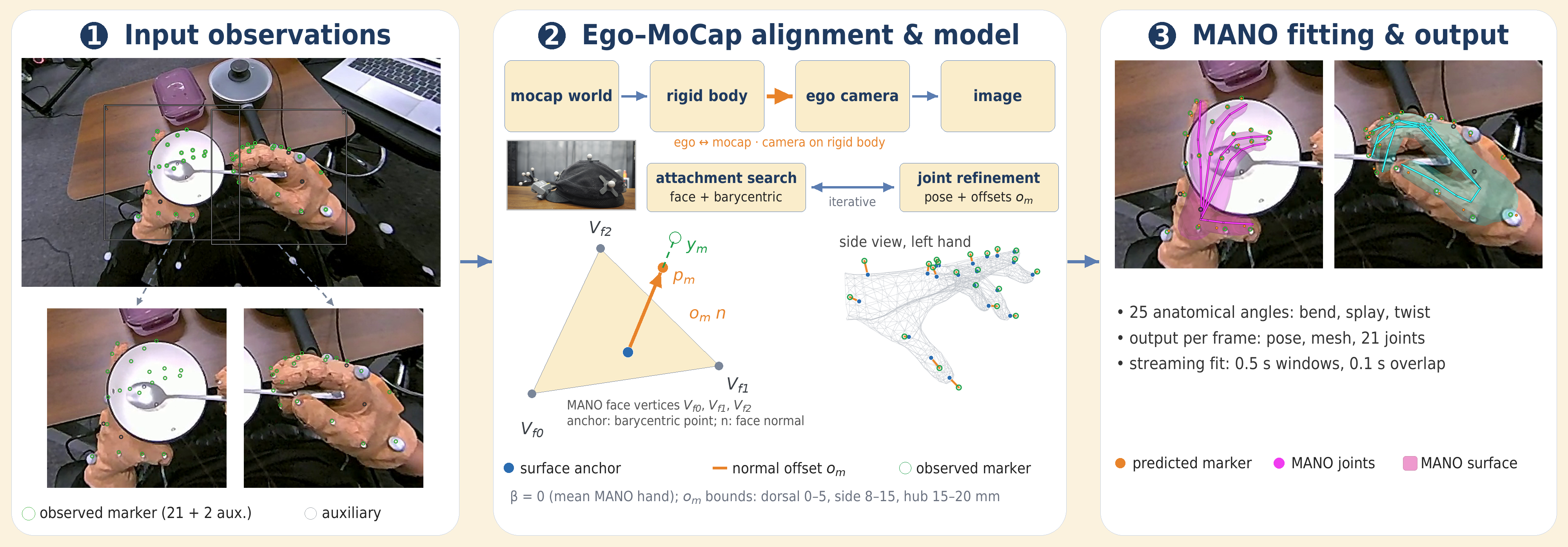}
\caption{\textbf{Gloved-hand motion compensation pipeline.} \textbf{1)} Egocentric observations
show the glove-mounted markers, including 21 markers used for fitting and two auxiliary markers per
hand. \textbf{2)} The mocap world, tracked rigid body, egocentric camera, and image are related by
the calibrated coordinate chain. Marker attachment search alternates with pose and offset refinement;
the schematic shows a MANO surface anchor, its normal offset, and the observed marker.
\textbf{3)} Fitting uses 25 anatomical angles and produces per-frame hand pose, surface mesh, and
21 joints; the overlays visualize the reconstructed hand. Motion is fitted in \SI{0.5}{s} windows
with \SI{0.1}{s} overlap.}
\label{fig:supp_glove_comp}
\end{figure}

\begin{figure}[t]
\centering
\includegraphics[width=\textwidth]{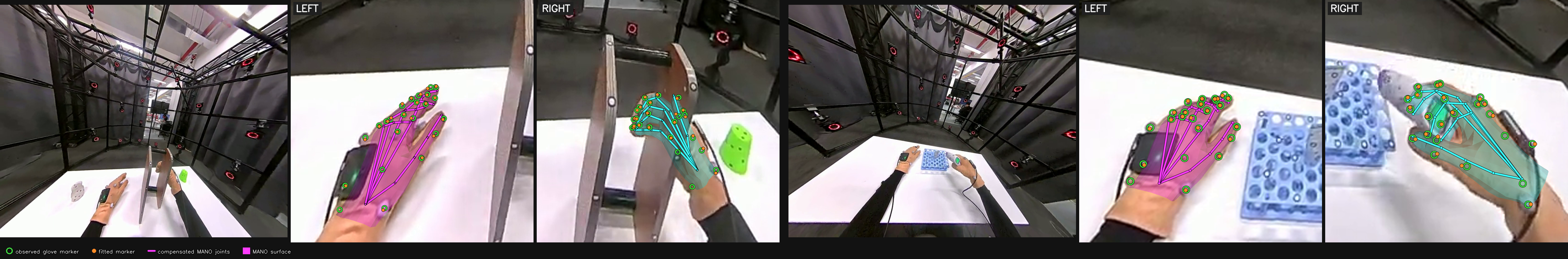}
\caption{\textbf{Gloved-hand reconstruction under egocentric occlusion.} Two selected examples
show interactions with a cup rack (left) and an infrared thermometer (right). Each group contains
the egocentric image followed by enlarged left- and right-hand views with projected reconstructions.
Green rings denote observed mocap markers and orange dots denote markers predicted by the fitted
MANO model; magenta and cyan overlays show the reconstructed left and right hands, respectively.
The object occludes parts of the hand in the egocentric image, while the projected overlays
illustrate the mocap-based reconstruction. These examples do not independently validate 3D
anatomical accuracy.}
\label{fig:glove_comp_occlusion}
\end{figure}

\paragraph{Gloved-hand motion compensation.}
Markers attached to the outside of the tactile glove are displaced from the underlying hand
surface, and this displacement changes direction as the hand articulates. To obtain an articulated
hand representation, we fit a MANO hand model~\cite{MANO} to selected mocap marker targets using the compensation
pipeline in Fig.~\ref{fig:supp_glove_comp}. Each fitted marker is associated with a surface anchor
and a bounded offset along the local surface normal. We first calibrate the marker attachments and
offsets from session recordings, then hold this layout fixed while fitting hand poses in sequential
overlapping windows. The resulting hand poses, meshes, and joints can be projected into the egocentric
images through the calibrated camera--mocap transformations. Figure~\ref{fig:glove_comp_occlusion}
illustrates these reconstructions in two interactions where manipulated objects obscure parts of the
hand from the egocentric view. Because the external optical mocap system observes glove-mounted
markers from multiple viewpoints, it can provide complementary 3D evidence even when the hand is
hidden in the egocentric image, provided that sufficient markers remain visible to the mocap cameras.
The compensated reconstruction can therefore serve as a mocap-based reference for evaluating
hand-pose estimates in challenging views. However, marker occlusion in the mocap system, glove
deformation, and model-fitting errors can still affect the result. These qualitative examples do not
independently establish anatomical accuracy or provide a quantitative comparison with vision-based
methods. Detailed model, optimization, and quality checks are described in
Appendix~\ref{sec:glove_compensation}.

\begin{table}[t]
\centering
\caption{\textbf{Sensor configuration.} Tactile specifications are per hand; the tactile sampling
rate is nominal. Image resolution and frame rate refer to the front stereo pair.}
\label{tab:sensors}
\small
\setlength{\tabcolsep}{4pt}
\begin{tabularx}{\textwidth}{@{}lXr@{}}
\toprule
Modality & Sensor configuration and output & Sampling rate (Hz) \\
\midrule
Egocentric vision & Four fisheye cameras, including a front stereo pair; images at
$1600\times1296$ resolution & 30 \\
Tactile sensing & Bimanual gloves; 783 tactile units across 15 regions per hand,
with \SI{1.5}{mm} sensor pitch & 100 \\
Hand motion & Optical mocap; 23 glove-mounted markers and 21 reconstructed hand joints per hand & 120 \\
Upper-body motion & Optical mocap; 32 suit markers and 13 reconstructed upper-body joints & 120 \\
Object motion & Optical mocap; six-degree-of-freedom rigid-body poses for registered objects & 120 \\
\bottomrule
\end{tabularx}
\end{table}

\paragraph{3D object assets and rigid-body tracking.}
Before collection, we 3D-scan objects to obtain textured surface meshes. Before each recording,
objects selected for tracking are registered as rigid bodies in Motive using fixed, asymmetric,
non-coplanar retroreflective marker layouts. During recording, only registered objects are tracked;
their distinct marker constellations enable object identification and 6-DoF pose estimation.
We align each scanned mesh with its marker configuration through sparse point-correspondence
search and rigid transformation fitting. The meshes and marker configurations are provided in a
common rigid-body frame, allowing valid tracked poses to place the object surfaces in the mocap world
frame. An ArUco-based validation compares image observations with mocap-driven projections after
camera--mocap extrinsic refinement. Hand occlusion can cause temporary tracking loss. Object geometry and hand motion support spatial analysis, but
geometric proximity alone does not establish physical contact, which is determined by human annotation.

\subsubsection{Time Synchronization}
\label{sec:sync}

Visual, tactile, and mocap devices operate on independent clocks, with different sampling rates
and potentially different recording windows. Clock offsets, drift, and transmission delays can
reduce temporal alignment accuracy, complicating the interpretation of multimodal observations
and the localization of contact boundaries. We map sample timestamps to a common UNIX time base:
hardware synchronization events align ego video with mocap, while periodic clock-offset correction
aligns tactile data to the same timeline.

\begin{table}[t]
\centering
\caption{\textbf{Comparison of HOI datasets.} Episodes include clips where reported. Tactile taxels
reports the number of tactile sensing units for glove-based capture (per hand for MT-HOI); -- indicates non-glove sensing.
Hand source indicates the hand-pose capture method, and Obj. 6-DoF denotes object pose. Frame-label
source describes how frame-level contact labels are obtained; Failure events indicates semantic
annotations of manipulation-failure events. $\checkmark$ and \ding{55} denote presence and absence, respectively.}
\label{tab:dataset_comparison}
\footnotesize
\setlength{\tabcolsep}{2pt}
\resizebox{\textwidth}{!}{%
\begin{tabular}{@{}c l r r r r r r r l c c l c@{}}
\toprule
 & & & \multicolumn{5}{c}{Dataset scale} & \multicolumn{4}{c}{Sensing and geometry} & \multicolumn{2}{c}{Contact annotation} \\
\cmidrule(lr){4-8}\cmidrule(lr){9-12}\cmidrule(l){13-14}
Tactile & Dataset & Year & Hours & Frames & Episodes & Tasks & Objects & Tactile taxels & Hand source & Obj. 6-DoF & Scanned mesh & Frame-label source & Failure events \\
\midrule
\multirow{8}{*}{\rotatebox{90}{No tactile}} & GRAB~\cite{taheri2020grab} & 2020 & -- & 1.6M & 1,334 & 4 & 51 & \ding{55} & mocap & $\checkmark$ & $\checkmark$ & mocap & \ding{55} \\
& DexYCB~\cite{chao2021dexycb} & 2021 & -- & 582K & 1,000 & 1 & 20 & \ding{55} & human & $\checkmark$ & $\checkmark$ & human & \ding{55} \\
& EPIC-KITCHENS-100~\cite{damen2022rescaling} & 2022 & 100 & 20M & 700 & -- & -- & \ding{55} & -- & \ding{55} & \ding{55} & human & \ding{55} \\
& HOI4D~\cite{liu2022hoi4d} & 2022 & 22.2 & 2.4M & 4,000 & 54 & 800 & \ding{55} & human & $\checkmark$ & $\checkmark$ & human & \ding{55} \\
& ARCTIC~\cite{fan2023arctic} & 2023 & -- & 2.1M & 339 & 2 & 11 & \ding{55} & mocap & $\checkmark$ & $\checkmark$ & mocap & \ding{55} \\
& EgoDex~\cite{hoque2026egodex} & 2026 & 829 & 90M & 338K & 194 & $\sim$500 & \ding{55} & on-device tracking & \ding{55} & \ding{55} & GPT & \ding{55} \\
& HOT3D~\cite{banerjee2025hot3d} & 2024 & 13.9 & 3.7M & 425 & -- & 33 & \ding{55} & mocap & $\checkmark$ & $\checkmark$ & mocap & \ding{55} \\
& SHOW3D~\cite{Rim_2026_CVPR} & 2026 & 20 & 4.3M & 1,200+ & -- & 21 & \ding{55} & multiview opt. & $\checkmark$ & $\checkmark$ & geometry & \ding{55} \\
\midrule
\multirow{7}{*}{\rotatebox{90}{With tactile}} & EgoPressure~\cite{zhao2025egopressure} & 2024 & 5 & 4.3M & 6,216 & 31 & -- & -- & HaMeR & \ding{55} & \ding{55} & tactile & \ding{55} \\
& OpenTouch~\cite{song2025opentouchbringingfullhandtouch} & 2025 & 5.1 & -- & 2900 & -- & 8000 & 169 & mocap & \ding{55} & \ding{55} & GPT+human & \ding{55} \\
& EgoTactile~\cite{zeng2026egotactile} & 2026 & 5.8 & 319K & 768 & -- & 63 & 162 & \ding{55} & \ding{55} & \ding{55} & tactile & \ding{55} \\
& TouchAnything~\cite{zhou2026touchanything} & 2026 & 20 & 2.1M+ & 1,891 & 208 & $\sim$1,000 & 256 & WiLoR & \ding{55} & \ding{55} & tactile & \ding{55} \\
& ACE-Data-0~\cite{cao2026acedata0humancentricambientcapture} & 2026 & 150 & 17M & 75K & 200 & 50 & -- & mocap & $\checkmark$ & $\checkmark$ & mocap + tactile & \ding{55} \\
& TouchScale~\cite{li2026touchscale500hourshuman} & 2026 & 500 & -- & $\sim$87K & $\sim$2K & 1,500+ & 880 & WiLoR & \ding{55} & \ding{55} & tactile & \ding{55} \\
\cmidrule(l){2-14}
& MT-HOI (ours) & 2026 & 100 & 43M & 1800 & 454 & 219 & 783 & mocap & $\checkmark$ & $\checkmark$ & human & $\checkmark$ \\
\bottomrule
\end{tabular}%
}
\end{table}

\paragraph{Vision and mocap synchronization.}
A hardware synchronization event is generated at each mocap camera exposure. The ego camera system
records the event timestamp on its local clock and the corresponding mocap frame index. We use
paired timestamps of the same events to estimate a clock mapping, then associate ego video and
mocap frames by timestamp. Alignment is assessed using valid event pairs and their temporal
residuals. Event pairing does not imply a shared clock or eliminate fixed offsets and residual drift
in the synchronization chain.

\paragraph{Vision and tactile synchronization.}
The tactile gloves and ego camera system use independent clocks. Bluetooth Low Energy (BLE) is
used to periodically estimate and correct their clock offset, aligning tactile data to the common
timeline. An independent \SI{10}{Hz} hardware signal is used to verify synchronization. The nominal
glove sampling rate is \SI{100}{Hz}; actual output rates and residual synchronization errors may vary.

\paragraph{Valid time windows.}
Because sensors start and stop independently, their recording windows may differ. We start
recording in the order tactile gloves, ego cameras, and mocap, and stop in reverse order. This
helps ensure that the glove and ego streams cover the mocap recording window. The raw data retain
each stream's original time range, while the metadata record the start and end times of each stream
and their intersection. Annotation and evaluation involving all three modalities are restricted to
this shared window. Analyses of contact boundaries should also account for sampling intervals,
residual synchronization error, and human annotation uncertainty.

\begin{figure}[htp]
\centering
\includegraphics[width=\textwidth,height=0.72\textheight,keepaspectratio]{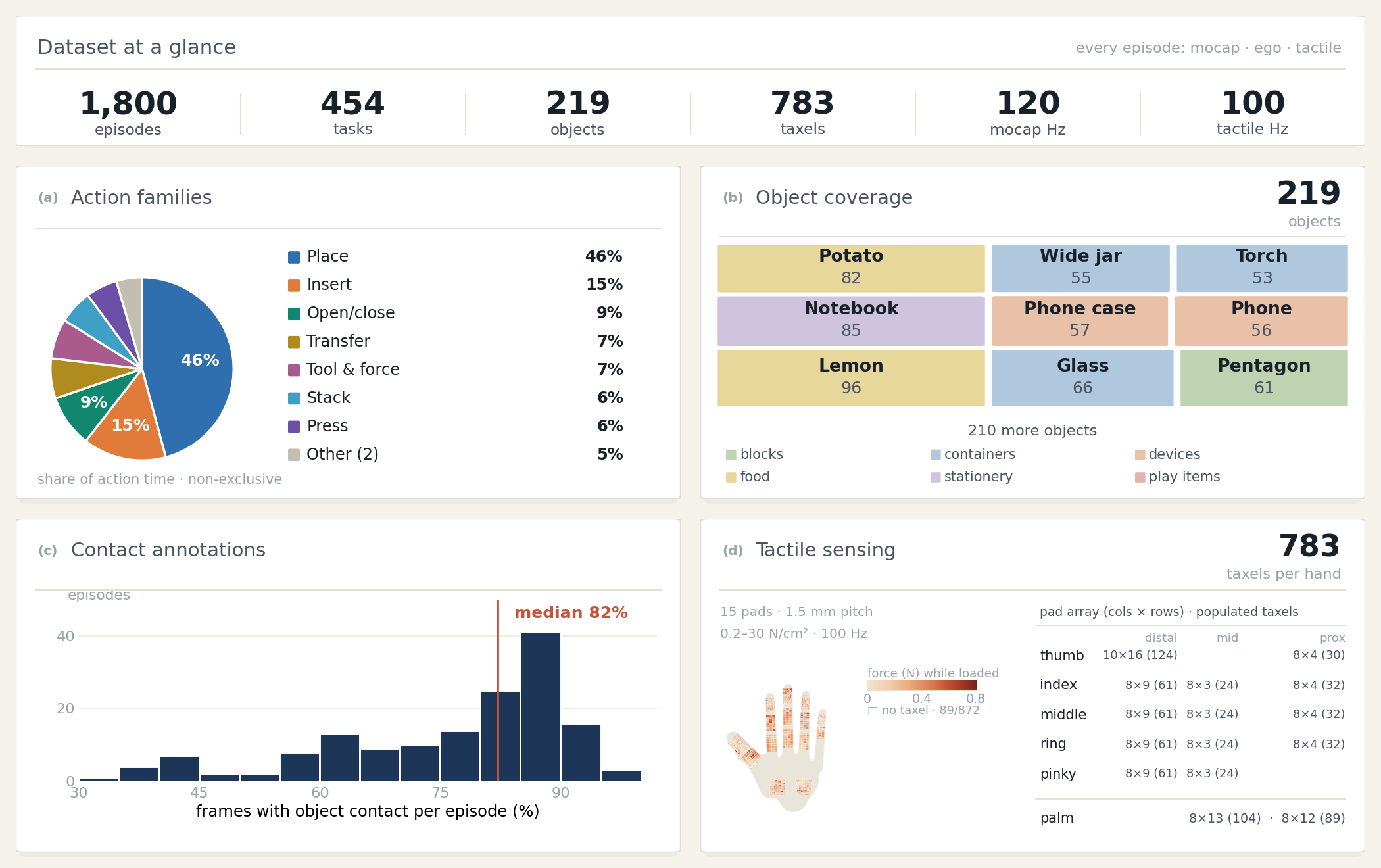}
\caption{\textbf{MT-HOI collection and sensing.} The panels illustrate scale, action-family and
object coverage, contact annotations, and tactile sensing. Action families are non-exclusive.}
\label{fig:dataset_stats}
\end{figure}

\subsection{Collection and Dataset Coverage}

\subsubsection{Data Collection and Task Design}
\label{sec:collection}

We design everyday manipulation tasks around four settings: kitchen, living room, study, and toy
area. Participants perform these tasks in a mocap environment using objects that vary in
shape, size, and function. The tasks combine actions such as grasping, placing, opening, inserting,
and using tools. Each episode contains time-aligned egocentric video, bimanual tactile measurements,
and mocap observations (Sec.~\ref{sec:acquisition}). Some tasks are recorded repeatedly, enabling
analysis of variations in motion and contact timing under the same task requirements.
Fig.~\ref{fig:dataset_stats} illustrates action coverage; action categories are not mutually
exclusive because a task may involve multiple actions.

The collection includes manipulation with one or both hands, with contact ranging from localized
fingertip contact to palm contact during grasping. Alongside successful executions, it
includes simulated manipulation failures, such as an object slipping after being
grasped. These cases allow contact transitions to be studied in relation to manipulation outcomes,
without equating a failure with loss of contact. Contact annotations are associated with the hand,
object, and interaction type, while failure events are separately annotated
(Sec.~\ref{sec:annotation}).

The tasks expose complementary limitations of the recorded modalities. A contact region can be
occluded in the egocentric view; light contact or contact outside the glove's sensing regions may
produce a weak or absent tactile response. The mocap system provides hand motion and the pose of registered
objects, but object tracking can be interrupted by marker occlusion. Moreover, geometric proximity
alone does not establish physical contact. Annotators therefore use the available visual, tactile,
and motion evidence together to determine contact intervals from initial contact to separation,
from which frame-level contact labels are derived. Sec.~\ref{sec:stats} describes dataset statistics
and observation availability, and Fig.~\ref{fig:dataset_examples} shows representative examples.

\subsubsection{Dataset Statistics and Curation}
\label{sec:stats}
\label{sec:curation}

\paragraph{Scale and coverage.}
MT-HOI comprises approximately 100 hours and 43 million frames across 1,800 episodes, 454 tasks,
and 219 objects, with scanned object meshes. Every episode provides synchronized egocentric video,
bimanual tactile measurements, mocap observations, and human interaction annotations.
Table~\ref{tab:dataset_comparison} compares MT-HOI with other datasets; Fig.~\ref{fig:dataset_stats}
illustrates aspects of the collection and tactile sensing.

\paragraph{Curation and observation validity.}
Recordings are curated for the availability and temporal alignment of all three modalities.
Each retained episode has a shared time window containing valid visual, tactile, and mocap
observations (Sec.~\ref{sec:sync}). Individual object poses may nevertheless be unavailable in
some frames because markers are occluded during manipulation. Such gaps are distinct from physical
non-contact and should be accounted for when analyzing geometric observations.

\paragraph{Interaction annotations and evaluation splits.}
\label{sec:annotation}
All episodes are accompanied by human interaction annotations. For each relevant hand and object,
annotators mark contact intervals using the synchronized observations; frame-level binary contact
labels are derived from these intervals. Semantic labels associate interactions with hand side,
object identity, and interaction type, as well as manipulation outcomes where applicable. This
representation preserves independent contact states for the two hands and distinguishes contact
from the outcome of an action. To reduce information leakage, repeated recordings of the same task are assigned to the same
training, validation, or test split.

\section{Conclusion}
\label{sec:conclusion}

MT-HOI brings together synchronized egocentric vision, tactile sensing, and mocap to support
contact-rich hand--object interaction research. Its multimodal observations and human annotations
provide a basis for studying hand pose, contact, tactile prediction, and manipulation outcomes. 
Future work could independently validate reconstructed hand poses, improve robustness to marker
occlusion, and evaluate hand-pose estimation, contact detection, and visuo-tactile prediction under
consistent task-level splits. Further data collection could expand the range of participants, objects,
and environments and include more naturally occurring failures, complementing the released dataset.

\clearpage
{\small
\bibliographystyle{ieeenat_fullname}
\bibliography{main}
}

\clearpage
\appendix
\section{Contributors and Acknowledgments}
\label{sec:contributors}

All contributors are listed alphabetically by first name. ($^\dagger$) indicates the Project Leader,
and ($^\ddagger$) indicates the Corresponding Author.

\noindent\textbf{Contributors:}
\begin{multicols}{3}
\raggedright
Chaozheng Guo \\
Guodong Wang \\
Huilin Li \\
Jiacheng Liu \\
Jialun Zhang \\
Junjie Liu$^\dagger$ \\
Li Zeng \\
Mengxin Pei \\
Shilong Jin \\
Siyou Tang \\
Weijin Lv \\
Xiangyi Zheng \\
Xichen Zhang \\
Xinmin Liu \\
Yinian Mao$^\ddagger$ \\
You Sun \\
Yunlong Zhang \\
Yuqi Jiang \\
Zhe Xin
\end{multicols}

\section{Overview}
\label{sec:supp_overview}

This appendix describes the hand-motion compensation method and presents qualitative examples:
\begin{itemize}
\item \textbf{Gloved-hand motion compensation} (Sec.~\ref{sec:glove_compensation},
Fig.~\ref{fig:supp_glove_comp}): a marker-based fitting method for recovering an articulated
hand model beneath the tactile glove.
\item \textbf{Multimodal interaction examples} (Sec.~\ref{sec:supp_examples},
Figs.~\ref{fig:supp_moments_grid} and~\ref{fig:supp_moments_objects}): synchronized egocentric
views, tactile maps, and 3D hand--object visualizations across diverse objects and actions.
\item \textbf{Manipulation-failure examples} (Sec.~\ref{sec:supp_failure_examples},
Fig.~\ref{fig:supp_failure_events}): egocentric sequences around human-annotated failure events.
\end{itemize}
These examples are illustrative and do not constitute a quantitative assessment of the dataset or
any detector.

\section{Gloved-Hand Motion Compensation}
\label{sec:glove_compensation}

Figure~\ref{fig:supp_glove_comp} in the main text illustrates the pipeline. Calibration of the tracked
camera rig relates egocentric observations to mocap markers. Each fitted marker has a MANO surface
anchor and a bounded normal offset. The layout is calibrated by alternating attachment search with
pose-and-offset refinement, then held fixed during reconstruction in sequential overlapping windows.
The resulting mesh and joints can be projected into the egocentric view.

\subsection{Marker attachment model}

Recovering 3D hand meshes from optical mocap markers can use optimization-based inverse kinematics
(IK)~\cite{han2018online,fan2023arctic,banerjee2025hot3d} or learned regressors of MANO parameters
from marker coordinates~\cite{xi2026egoemg}. Learned regressors depend on predefined marker topologies
and may require retraining when glove hardware or marker placement changes. We instead fit the MANO
model~\cite{MANO} to glove-mounted markers using optimization-based IK, explicitly accounting for their
displacement from the hand surface. Different layouts can be accommodated by redefining candidate
regions and constraints without network retraining, although accuracy still depends on calibration and
marker support.

Glove-mounted markers can be displaced from the skin, and their offset direction changes with hand
articulation, making a single rigid translation insufficient. The capture software's template skeleton
also differs from the wearer's hand surface. We model the surface-to-marker distance explicitly and
use the software's hand solution to initialize the pose.

Each glove carries 23 reflective markers tracked at \SI{120}{Hz}. We fit the 21 primary markers
used by the capture software---one central dorsum marker and four per digit---and leave the two
auxiliary markers unused. Each fitted marker has a fixed attachment to a MANO mesh face and a
non-negative standoff along its normal. For marker $m$ in frame $t$, the predicted position is
\begin{equation}
\label{eq:glove_marker_model}
\widehat{\mathbf{y}}_{tm} =
\sum_{j=1}^{3} b_{m,j}\mathbf{V}_{t,f_m(j)} + o_m\mathbf{n}_{t,f_m},
\qquad b_{m,j}\geq 0,\quad \sum_{j=1}^{3}b_{m,j}=1,
\end{equation}
where $f_m$ is the attached face, $\mathbf{V}_{t,f_m(j)}$ its posed vertices, $\mathbf{b}_m$ the
barycentric coordinates, $\mathbf{n}_{t,f_m}$ the outward face normal, and $o_m$ the normal offset.
The face, barycentric coordinates, and offset are shared across frames while the surface point and
normal move with the articulated hand. Candidate faces for each marker are restricted to the
protocol-defined anatomical surface region of the corresponding wrist, carpometacarpal (CMC),
metacarpophalangeal (MCP), interphalangeal (PIP/DIP/IP), or fingertip segment.

The MANO skin mesh does not directly capture the glove's outer geometry, and the glove shell has a
fixed size independent of the wearer's hand dimensions. We therefore fix both native MANO models to
the mean shape (zero shape parameters) and use bounded normal offsets:
\begin{itemize}
\item \SIrange{15}{20}{mm} for the central dorsal wrist/palm marker, which is mounted atop
the glove's dorsal battery and electronics module;
\item \SIrange{8}{15}{mm} for the three proximal base markers at the thumb, index, and little
fingers, which use larger-diameter reflective spheres;
\item \SIrange{0}{5}{mm} for the remaining 17 flat dorsal phalangeal and fingertip markers.
\end{itemize}
These bounds are engineering priors for the fit, not independently measured glove thicknesses or
anatomical distances.

\subsection{Anatomical joint constraints and fitting objective}
Optimizing all 45 MANO finger pose parameters from sparse dorsal markers is under-constrained and
prone to unnatural twist. We define a local bend--splay--twist basis for each of the 15 finger joints
and optimize 25 anatomical degrees of freedom per frame, plus root translation and rotation. All 15
joints permit bend; the five proximal joints (thumb CMC and four non-thumb MCP joints) also permit
splay and twist, giving 15 bend, 5 splay, and 5 twist angles. The other ten joints---thumb MCP and
the interphalangeal joints of all five digits---are one-DoF hinges. The angles are mapped back to
MANO's 45-D axis-angle representation.

We minimize an objective combining marker fidelity, joint-range penalties, and layout and motion
regularization:
\begin{equation}
\label{eq:glove_total_objective}
\mathcal{L}=\mathcal{L}_{\mathrm{data}}+\mathcal{L}_{\mathrm{range}}
+10^{-3}\bigl(\mathcal{L}_{\mathrm{anchor}}+\mathcal{L}_{\mathrm{offset}}
+\mathcal{L}_{\mathrm{vel}}+\mathcal{L}_{\mathrm{acc}}\bigr).
\end{equation}
The shape regularizer is omitted here because the shape is fixed to zero and the term vanishes.
For calibration frames, the data term is
\begin{equation}
\label{eq:glove_data_loss}
\mathcal{L}_{\mathrm{data}}=\frac{1}{N}\sum_{(t,m)\in\mathcal{V}} c_{tm}\,
\rho\!\left(\frac{\lVert\widehat{\mathbf{y}}_{tm}-\mathbf{y}_{tm}\rVert}
{\sigma_d}\right),\qquad \sigma_d=\SI{3}{mm},
\end{equation}
where $\mathbf{y}_{tm}$ is the selected target, $\mathcal{V}$ is the set of valid targets,
$N$ is their count, $c_{tm}$ is the target weight, and $\rho$ is the unit-breakpoint Huber loss.
The selected targets have unit weight in our fitting pipeline. For windowed reconstruction,
normalization also accounts for observations appearing in multiple windows. The robust loss limits
the influence of large residuals; it does not eliminate the effects of mislabelling or occlusion.

The range term penalizes only deviations outside the configured joint-angle intervals, on a
$2^\circ$ scale. The splay axes of the four non-thumb MCP joints are excluded from this penalty.
The anatomical ranges are engineering priors, not validated subject-specific physiological limits.
The anchor term penalizes displacement of the predicted marker from its initialized position in a
neutral hand pose, on a \SI{3}{mm} scale; permitted surface regions are constrained separately.
The offset term favours smaller standoffs using a \SI{30}{mm} normalization scale, which is not an
upper bound. This regularization helps reduce the ambiguity between dorsal offsets and translating
the hand toward the palm. With the layout frozen during motion reconstruction, the offset term is
constant and the anchor term is inactive. Velocity and acceleration terms regularize root translation
and root and local joint rotations on scales of \SI{1}{m/s}, \SI{10}{rad/s}, \SI{10}{m/s^2}, and
\SI{100}{rad/s^2}, respectively. They are evaluated over valid neighboring frames with duration
weighting; gaps are handled as described below.

\subsection{Calibration and motion reconstruction}
Estimation proceeds in two stages: per-session layout calibration followed by per-episode motion
reconstruction.

\paragraph{Observation selection and mocap initialization.}
For each marker and frame, we use the capture software's fitted position when available, otherwise
the labelled optical marker. Fitted positions are reconstructed from the software's hand skeleton by
forward kinematics and are not necessarily independent optical measurements, even when a labelled
marker is visible. We initialize MANO poses from the software's hand solution by aligning palm markers
to the MANO wrist and MCP joints and mapping local finger rotations into the 25-DoF space.

\paragraph{Stage 1: Marker attachment and offset calibration.}
The 21-marker layout is calibrated from recorded session segments. Each segment is divided at 60\%
and 80\% of its duration into calibration, validation, and held-out test portions, with guard
intervals at the boundaries. This internal split is distinct from the dataset evaluation splits
(Sec.~\ref{sec:annotation}). On the calibration portion, we alternate continuous refinement of
per-frame poses, in-face positions, and bounded offsets using Adam followed by L-BFGS with a discrete
search over candidate faces in each marker's allowed region. The search evaluates the full objective
and retains the best face and in-face attachment. After each alternation, poses are fitted on the
validation portion with the layout fixed; validation error is monitored for early stopping. The
held-out test portion can assess the frozen layout independently of its selection.

\paragraph{Stage 2: Sequential sliding-window motion reconstruction.}
Each full-rate (\SI{120}{Hz}) episode is reconstructed with the calibrated layout and mean shape
frozen. Sequences are partitioned at segment or split boundaries, excluded frames, or time gaps over
\SI{0.1}{s}, so temporal terms do not bridge these gaps. Within each component, poses are optimized
in \SI{0.5}{s} windows with a \SI{0.4}{s} stride (\SI{0.1}{s} overlap). Previously finalized poses
in the overlap prefix are fixed as boundary conditions for the velocity and acceleration terms. New
frames are initialized from pose estimates, optionally corrected using differences between previously
finalized poses and their initial estimates. Each frame is finalized once. Window fitting uses
observations within the window and entails latency; it is neither single-frame causal inference nor a
guarantee of continuity. The solved root pose and 45-D MANO finger parameters determine the mesh and
21 joints (16 native skinning joints and 5 fingertip vertices), which are mapped to the egocentric
cameras through the calibrated camera--mocap transforms.

\subsection{Quality flags}
A reconstructed frame is flagged when any of the following conditions holds:
\begin{itemize}
\item the frame RMS marker residual exceeds \SI{5}{mm};
\item any single visible marker residual exceeds \SI{10}{mm}, or either primary reference marker
(the central dorsal wrist/palm marker or the thumb-base marker) exceeds
\SI{5}{mm};
\item a checked anatomical joint angle exceeds its soft limit by more than $2^\circ$, or the
angle decomposition is invalid; the four non-thumb MCP splay axes are excluded from the range check;
\item the frame lacks complete 21-marker support, has a finger without visible markers, or lacks at
least three non-collinear observed and predicted marker pairs; or
\item a marker residual is non-finite.
\end{itemize}
These checks assess agreement with the selected fitting targets and observation support; they do
not independently establish anatomical accuracy. Software-derived target error, mocap occlusion,
glove deformation, the mean-shape assumption, and camera calibration errors can affect the result.
The compensated poses and meshes are therefore mocap-based references rather than anatomical ground
truth.

\section{Additional Multimodal Examples}
\label{sec:supp_examples}

\begin{figure}[p]
\centering
\includegraphics[width=\textwidth,height=0.82\textheight,keepaspectratio]{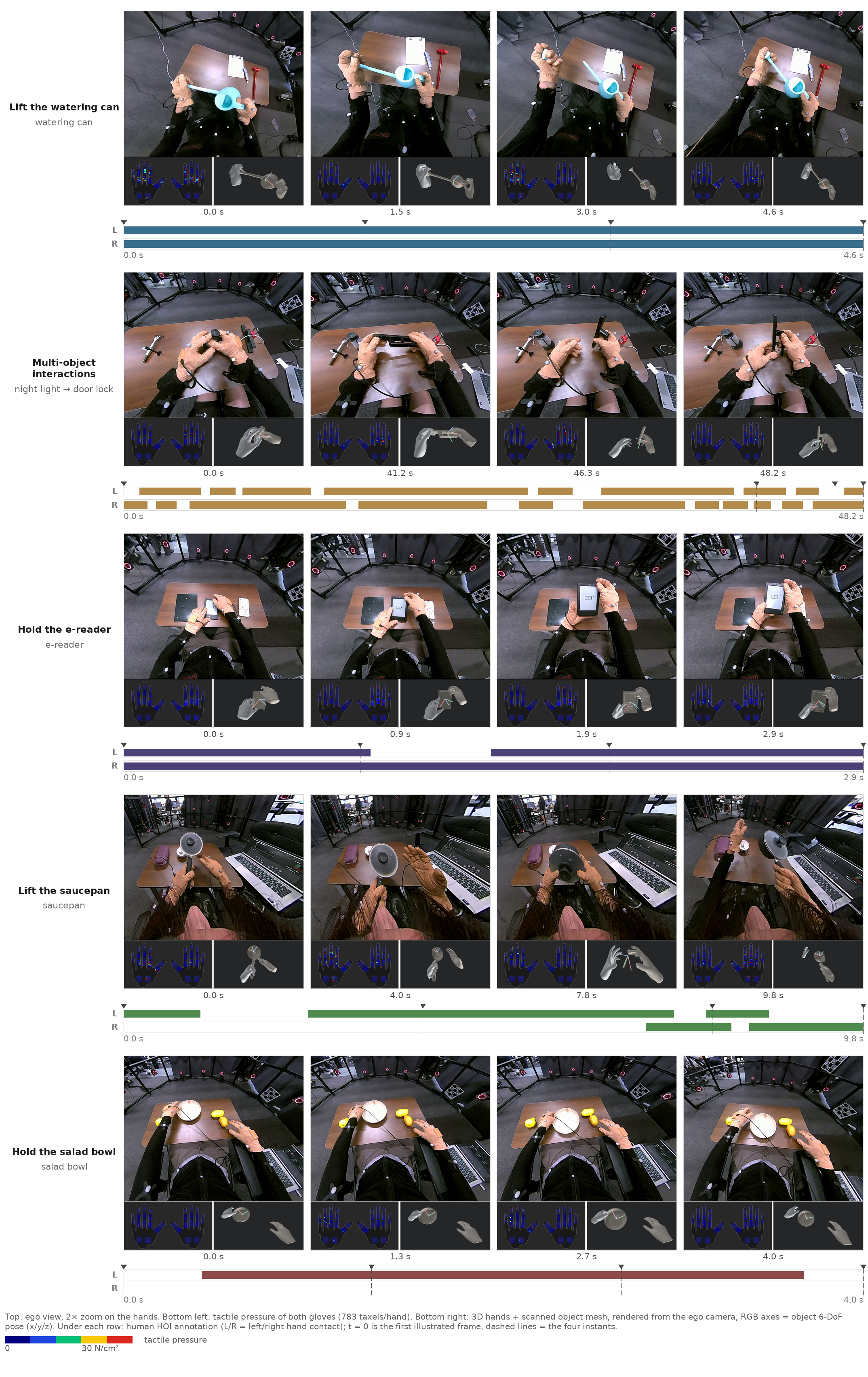}
\caption{\textbf{Multimodal interaction examples.} Each row shows four selected moments from an
MT-HOI episode. At each moment, an egocentric hand-centered view is accompanied by bimanual tactile
maps and a 3D hand--object visualization. The L and R timelines show human-annotated contact
intervals for the left and right hands; dashed lines indicate the displayed moments. Times are
relative to the first displayed frame in each row. Colors in the tactile maps are normalized per
episode and hand, and should not be compared as absolute pressure across hands or episodes.}
\label{fig:supp_moments_grid}
\end{figure}

\begin{figure}[p]
\centering
\includegraphics[width=\textwidth,height=0.82\textheight,keepaspectratio]{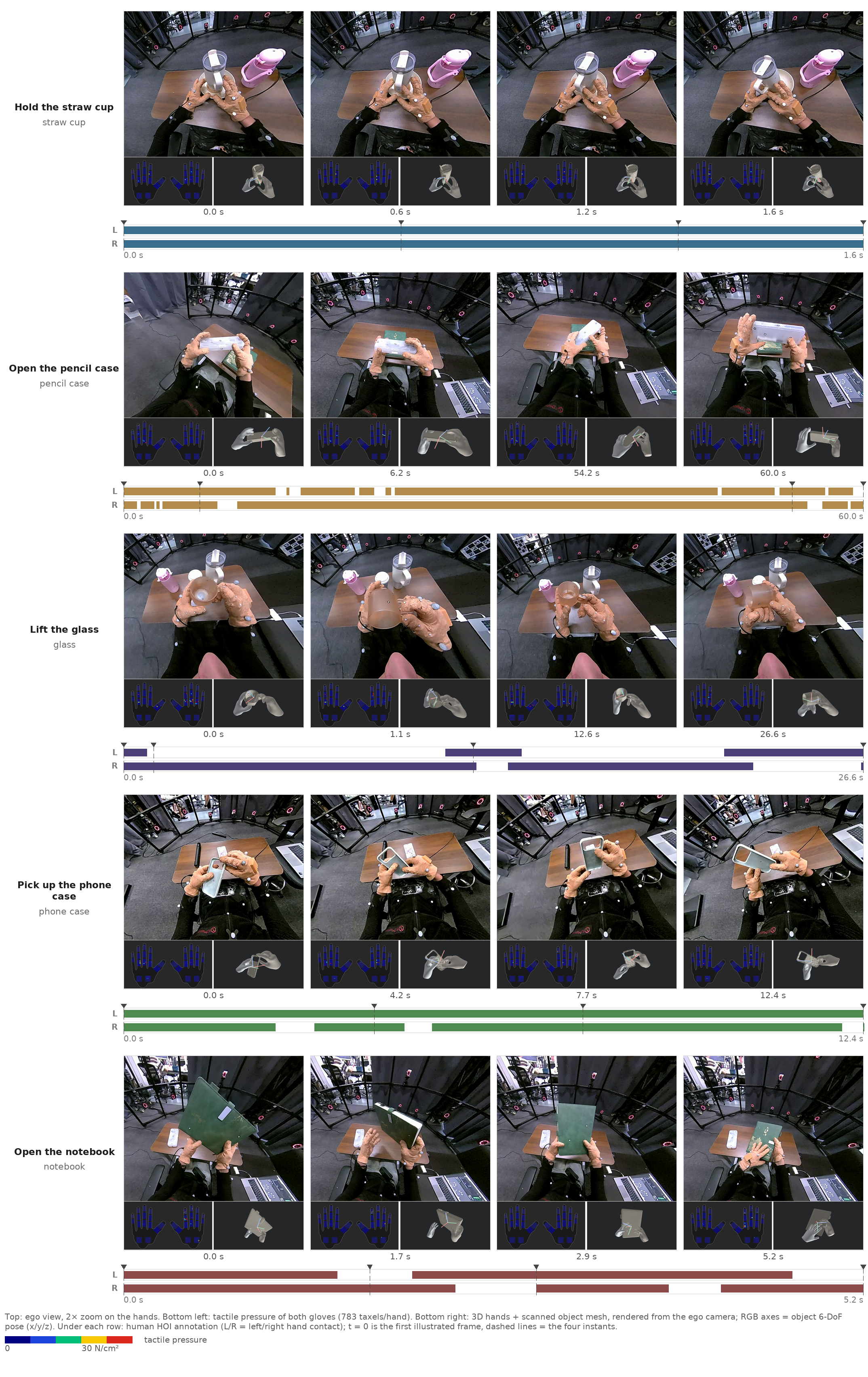}
\caption{\textbf{Additional object and manipulation examples.} Rows show episodes involving a
straw cup, pencil case, glass, phone case, and notebook. Each row presents four selected moments
with an egocentric hand-centered view, bimanual tactile maps, and a 3D hand--object visualization.
The L and R timelines show human-annotated contact intervals, and dashed lines mark the displayed
moments. Times are relative to the first displayed frame in each row. Tactile colors are normalized
per episode and hand and do not provide an absolute pressure comparison across hands or episodes.}
\label{fig:supp_moments_objects}
\end{figure}

Each row in Figs.~\ref{fig:supp_moments_grid} and~\ref{fig:supp_moments_objects} shows four selected
moments from an episode: an egocentric hand-centered view above bimanual tactile maps and a 3D
hand--object visualization. Left- and right-hand timelines show human-annotated contact intervals;
dashed lines mark the displayed moments. Times are relative to the first displayed frame, not
necessarily the episode start, and moments need not be equally spaced.

Figure~\ref{fig:supp_moments_grid} includes lifting a watering can, holding an e-reader, lifting a
saucepan, and holding a salad bowl, as well as a multi-object episode that switches from a night
light to a door lock. The different hand configurations and contact timelines illustrate how the
active hand and contact state can change within an episode.
Figure~\ref{fig:supp_moments_objects} shows additional objects and actions: holding a straw cup,
opening a pencil case, lifting a glass, picking up a phone case, and opening a notebook. These
examples highlight the variety of object geometry and manipulation context captured by the dataset.

\subsection{Manipulation-failure examples}
\label{sec:supp_failure_examples}

\begin{figure}[p]
\centering
\includegraphics[width=\textwidth,height=0.82\textheight,keepaspectratio]{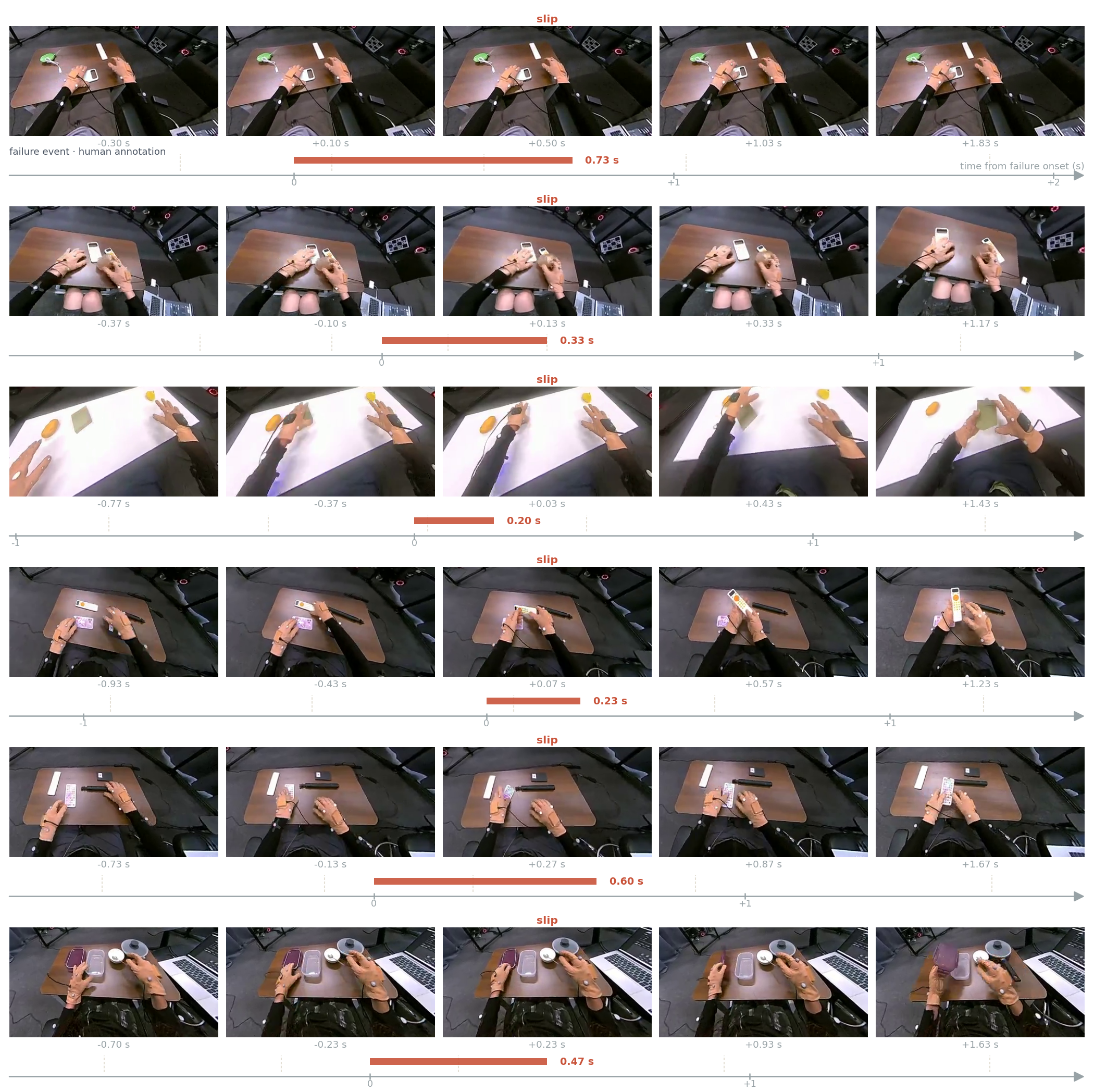}
\caption{\textbf{Examples of simulated manipulation failures.} Each row shows five selected
frames from an egocentric recording around one human-annotated failure event. Coral bars mark the
annotated failure intervals, and dashed lines indicate the displayed frame times. Times are relative
to the onset of each failure interval; negative values indicate moments before the annotated onset.}
\label{fig:supp_failure_events}
\end{figure}

Figure~\ref{fig:supp_failure_events} presents six simulated manipulation-failure events. Each row
shows five selected egocentric frames around a human-annotated failure interval, including moments
before and after the interval. The examples include failed grasps, objects slipping from the
fingers, and objects turning as they are lifted. The annotated failure interval describes an
unintended manipulation outcome rather than a contact state: a hand can remain in contact with an
object while the manipulation fails, and the two intervals need not coincide.

\end{document}